\documentclass[10pt,twocolumn,letterpaper]{article}

\usepackage{wacv}              % To produce the CAMERA-READY version
\definecolor{wacvblue}{rgb}{0.21,0.49,0.74}
\usepackage[pagebackref,breaklinks,colorlinks,allcolors=wacvblue]{hyperref}

\usepackage{microtype}
\usepackage{graphicx}
\usepackage{subcaption}
\usepackage{amsmath}
\usepackage{amssymb}
\usepackage{mathtools}
\usepackage{amsthm}
\usepackage[capitalize,noabbrev]{cleveref}
\usepackage{enumitem}
\usepackage{multicol}
\usepackage{multirow}

\newcommand{\se}[1]{{\scriptsize$\pm$#1}}
\newcommand{\blue}[1]{\textcolor{blue}{#1}}
  
\theoremstyle{plain}

\theoremstyle{definition}

\theoremstyle{remark}

\def\wacvPaperID{2294} % *** Enter the WACV Paper ID here
\def\confName{WACV}
\def\confYear{2027}

\title{Conceptual Plasticity for Online Domain-Incremental Vision Learning}

\author{ Shruthi Gowda\\
Eindhoven University of Technology\\
\and
Ashhar Aziz\\
IIIT-Delhi\\
\and
Elahe Arani\\
Eindhoven University of Technology\\
\and
Bahram Zonooz\\
Eindhoven University of Technology\\
}

\begin{document}
\maketitle
\begin{abstract}
Learning in the wild requires vision models to adapt online to non-stationary data while staying robust to distribution shift. In this setting, each data sample is observed once and past data cannot be stored, making naive fine-tuning of pretrained models prone to forgetting and weak cross-domain generalization.
Inspired by how the human brain organizes experiences around semantic concepts, we propose Concept Routing (CoR), a novel approach for online adaptation of frozen pretrained vision models that enforces targeted updates guided by semantic concepts. Instead of relying on domain identifiers or domain-specific modules, CoR routes each sample to a small set of concept-specific router heads, restricting optimization to concept-aligned subspaces. This mitigates gradient interference across unrelated samples while enabling transfer across shared concepts. For severe shifts, CoR++ version adds controlled plasticity by updating only the encoder tail using low-rank adaptations. Across multiple architectures and Domain-IL benchmarks, CoR and CoR++ consistently improve accuracy over prior continual learning baselines, while remaining parameter- and compute-efficient. Our results suggest that concept-level routing provides an effective and efficient mechanism for continual adaptation under realistic distribution shift.

\end{abstract}
    
\section{Introduction}
\label{sec:intro}

Real-world vision systems must continually adapt to evolving environments, as data rarely remain stationary. Vision models encounter conditions that were not present during training, such as new sensors, weather, lighting, artistic styles, or acquisition pipelines \cite{gama2014survey}. Domain-Incremental Learning (Domain-IL) is a continual learning \cite{mccloskey1989catastrophic, french1999catastrophic} setting in which the label space remains fixed while the input distribution changes over time, and the model must preserve knowledge across domains \cite{van2022three}. The online setting is closer to the real world deployment use case because data arrive as a stream, each sample is observed once, and past data may be unavailable due to memory, latency, or privacy constraints. The model must retain performance on earlier domains as new ones arrive, which is stability. It must also adapt quickly to the new domains, that is, plasticity. This is the stability-plasticity trade-off and is a challenge in domain-IL.

% the system must remain robust to evolving distributions while continuously integrating new knowledge—making it both relevant and challenging.

\begin{figure*}[t] 
\begin{center}
\includegraphics[width=\linewidth]{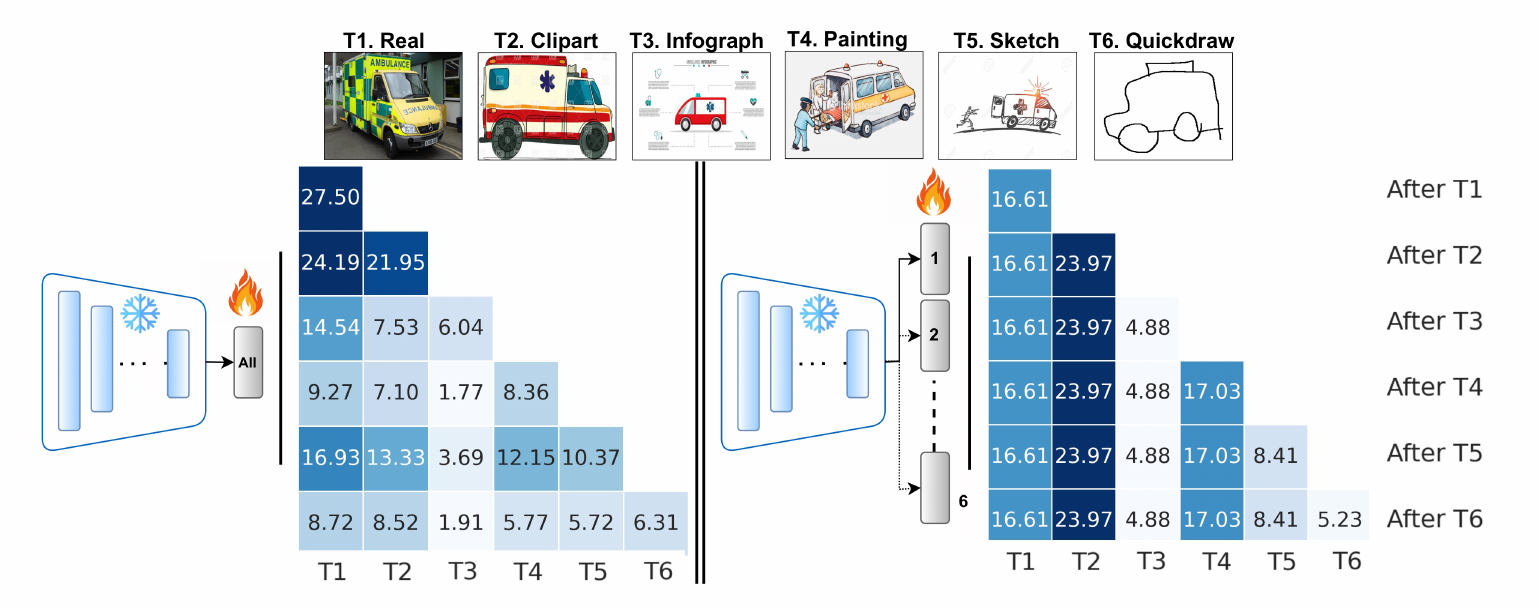}
\caption{{Online domain-incremental learning using pre-trained vision encoders on DN4IL dataset with six domains. Per-domain accuracy heatmap on (left) a single head on all tasks (shows forgetting); (right) domain-specific heads that require domain ID at test time (no forgetting but limited transfer). The diagonal shows in-task accuracy; off-diagonals show retention on earlier domains.}}
\label{fig:ptm}
\end{center}
\end{figure*}

Recent progress in pretrained vision models (PTM) has changed the way continual learning systems are designed. Methods adapt pretrained encoders through prompts, adapters, or consolidation mechanisms \cite{wang2022learning, wang2022dualprompt, gao2024consistent, zhou2025revisiting, dce}. These approaches provide a strong starting point, but online Domain-IL still exposes a fundamental question that pretraining alone does not answer. Since all domains share the same class set, the model should reuse structure learned in earlier domains rather than relearning it. However, existing designs often fall into two unfavorable extremes. First, shared-update designs such as a single classifier expose all classes to the same stream of updates, which can create gradient cross-talk and bias the decision boundary toward the most recent domain. Second, isolated-update designs such as domain-specific classifier heads separate parameters by domain and reduce this interference, as illustrated in Fig.~\ref{fig:ptm}, but they also fragment class knowledge, limit forward transfer from other domains, and often require domain identity at inference \cite{lopez2017gradient}. In addition, many PTM-based methods operate under relaxed assumptions, such as multiple epochs per domain, replay buffers, or explicit task boundaries, which are misaligned with online Domain-IL.

Thus, with a PTM providing a rich feature basis, the core challenge is \emph{plasticity localization}, or deciding which parameters to adapt so as to limit interference while reusing knowledge across domains. We hypothesize that semantic concept groups provide a useful structure for this assignment. Language provides a practical way to access that structure because, unlike visual features, language attributes of a class do not shift with the domain. For example, cars, trucks, and buses may appear as photographs, sketches, or low-resolution images, yet their semantic attributes consistently place them closer to the "vehicle" group than to chairs or keyboards. Classes that share such attributes form coherent concept groups, and each define a natural cluster whose internal relationships persist across domains. This view is also aligned with semantic memory in humans, where knowledge is organized through relationships among concepts and new observations can be integrated by linking them to an existing structure \cite{binder2011neurobiology, tulving1972episodic}. In online Domain-IL, concept-level organization can define reusable adaptation pathways shared across related classes and insulated across unrelated ones. 
%Grouping classes by semantics therefore provides a domain-invariant prior for deciding which classes should share update parameters. 
% This motivates a framework that treats semantic concepts as the organizing structure to construct concept-level routing.

% In strict online Domain-IL, sequential updates can therefore drift toward such domain-specific correlates, sharpening decision boundaries on superficial features while eroding cross-domain generalization. 

We propose \textbf{Concept Routing} (\textbf{CoR}), a novel, lightweight, and scalable framework for online Domain-IL with pretrained vision models. CoR organizes streaming adaptation through concept-level pathways that are constructed once from language-induced semantic groups and enables \emph{localized} and \emph{targeted} updates rather than global or task-wise rewriting. Each incoming sample updates only the pathway associated with its concept group, which localizes plasticity while preserving shared structure across related classes. At inference, CoR dynamically routes each input to a concept pathway without using domain identity. We instantiate CoR with lightweight concept router heads on top of a frozen pretrained vision encoder. For stronger distribution shifts, we introduce \textbf{CoR++}, which adds controlled plasticity through low-rank updates in the final encoder blocks while keeping most pretrained parameters stable. 
%Together, CoR and CoR++ provide two operating points for concept-level adaptation under strict online constraints.
Our contributions include:

\begin{itemize}
% [topsep=0pt, itemsep=0pt, parsep=0pt, partopsep=0pt]
    \item A novel, ID-free concept-routing framework for online Domain-IL of frozen pre-trained vision models.
    \item {CoR} and {CoR++} variants that organize localized updates around {semantically coherent concept groups}, reducing interference while maintaining transfer across related classes.
    \item Strong performance on multiple challenging datasets and architectures with a low compute footprint - On ViT-OfficeHome, CoR trains roughly $150\times$ fewer parameters than full ViT adaptation.
    % \item Fixed concept router heads that do not grow with the number of tasks, while maintaining millisecond-level inference latency for real-time edge deployment
    % \item CoR offers high computational efficiency - millisecond inference latency—making them suitable for real-time continual adaptation in deployed systems.
\end{itemize}

\section{Related Works}
\paragraph{Continual Learning.}
%A common taxonomy in CL is \emph{task-incremental}, \emph{class-incremental}, and \emph{domain-incremental} scenarios depending on whether the output space changes or only the input distribution shifts across tasks \cite{van2022three}. In Domain–incremental learning (Domain-IL), the class label set remains fixed while the input distribution changes. 
To mitigate forgetting, replay-based methods \cite{derpp, gdumb, aljundi2019gradient, isele2018selective, caccia2021new} store a subset of past data for rehearsal; ER-ACE also couples replay with class-balanced (anti-conflict) losses to reduce bias toward recent classes \cite{caccia2021new}. Replay is effective, but can be challenging in strict online settings due to memory/privacy constraints.
Regularization methods \cite{aljundi2018memory, chaudhry2018riemannian} constrain parameter drift across tasks.
oEWC \cite{ewc} uses Fisher-based importance, while SI \cite{si} accumulates path-integral importance to discourage changing parameters that previously reduced loss. However, they can often suffer under large distribution shifts,
Dynamic architectural approaches \cite{packnet, pnn} reduce interference by allocating task-specific capacity, e.g., expanding the network, or learning new sub-networks. 
%These typically increase model size and may also require task boundaries.
%However, capacity expansion typically assumes multi-epoch training and/or task identifiers, which limits practicality in online Domain-IL.

\paragraph{Pre-trained Models-based Continual Learning.}

With the advent of large pre-trained models, many continual learning methods improve adaptation by reusing a frozen or lightly tuned encoder and learning small task-specific modules. Prompt-based methods learn a pool of prompts and retrieve a subset for each input  \cite{wang2022learning}. 
%DualPrompt \cite{wang2022dualprompt} separates general and expert prompts to improve transfer, while 
S-Prompts \cite{wang2022s} targets Domain-IL by learning domain-specific prompts selected with nearest-neighbor retrieval. CODA-Prompt \cite{gao2024consistent} replaces hard prompt retrieval with an attention-weighted combination, reducing prompt selection overhead.

Other PTM-based methods rely on replay, prototype classifiers, or heavier consolidation. SimpleCIL \cite{zhou2025revisiting} revisits PTM-based CIL with a streamlined prototype-based recipe, while MEMO \cite{zhoumodel} studies memory-efficient rehearsal with careful sampling and tuning. Several recent works target domain-IL via multi-stage experts. DCE \cite{dce} addresses domain and class imbalance by training multiple frequency-aware experts and a dynamic selector, to improve specialization. 
%DUCT \cite{duct} preserves both prediction logits and feature topology through dual consolidation, and adapts and merges the large pretrained backbone across domains. 
These designs improve accuracy under relaxed training budgets, but require additional training stages, repeated optimization, or specialist selection.

A common limitation is that many of these approaches are not online and might not be efficient in streaming or resource-constrained settings. They often use multiple epochs per domain, replay buffers, multi-stage retraining, or task/domain identity during training or inference. Prompt- and domain-specific adapters can also over-specialize to recent domain statistics. Our work aims to organize plasticity around semantic concept groups, enabling single-pass adaptation with ID-free routing at inference.

% Our work instead routes updates by \emph{semantic groups} shared across domains and trains compact group heads (and optional low-rank updates), aiming to preserve generic PTM features while maintaining an unbiased classifier in the online Domain-IL setting.**

% \textbf{Online continual learning} brings additional challenges: in this realistic, streaming protocol, each example is seen only once (or very few times), usually without the aid of large rehearsal buffers or re-training cycles. This setting tightens the stability-plasticity dilemma yet is underexplored, especially for domain-incremental problems with frozen PTMs. While some classic online methods exist (e.g., Online-EWC), their regularization is often not robust to major domain shifts. Recent approaches like VR-MCL \cite{} extend meta-learning and regularization into the online CL regime, but are more commonly benchmarked on class-incremental, not domain-incremental, tasks—and may struggle when the label set is fixed and only the domain distribution changes.

\section{Concept Routing Framework}
\label{sec:method}

\begin{figure}[t] 
\begin{center}
\includegraphics[width=\linewidth]{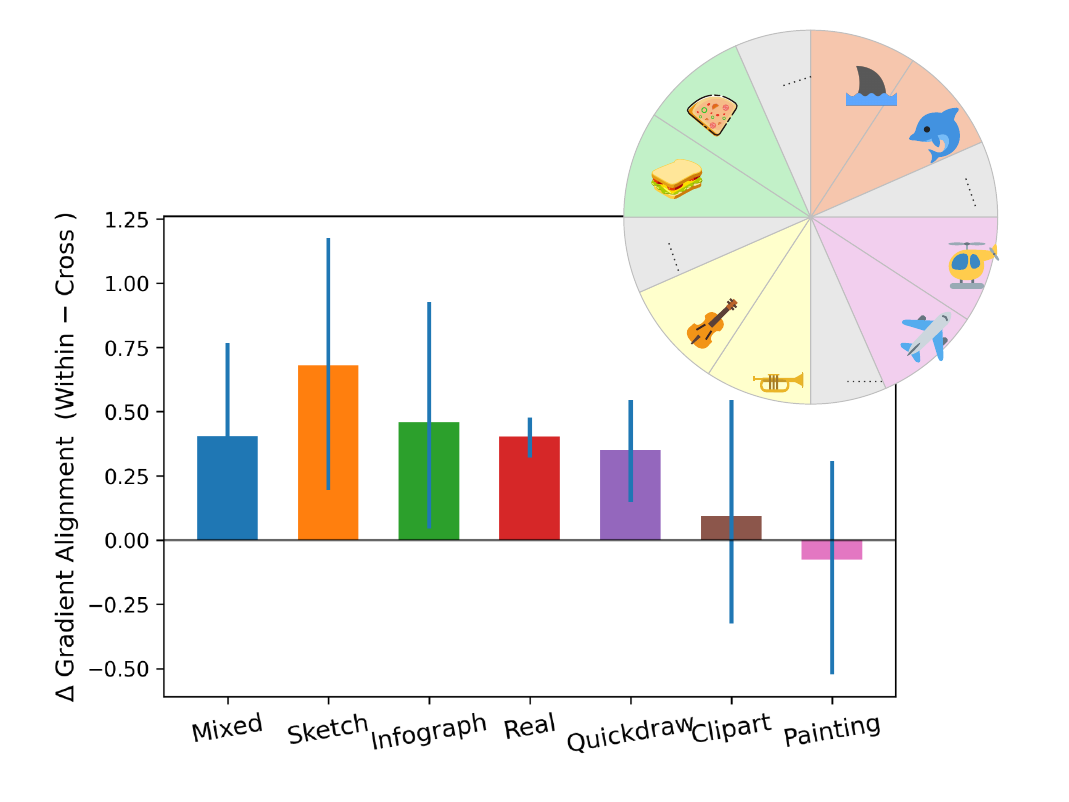}
\caption{Within- vs. cross-group gradient cosine similarity. $+$ $\Delta$ - updates for classes in the same concept group align more. Grouping by semantic concepts reduces interference.}
\label{fig:sim}
\end{center}
\end{figure}

% \textit{"Our goal is to leverage rich representations from pre-trained vision models and perform efficient targeted adaptation in an online domain-incremental setting".}

\subsection{Motivation and Empirical Analysis}
\label{sec:grad-analysis}

Online Domain-IL requires a model to adapt to each incoming domain while preserving a stable decision structure over the same label space. We begin with a simple diagnostic on the six-domain DN4IL benchmark \cite{gowda2024dual}. Using a frozen ImageNet-pretrained ResNet-18, we compare two natural baselines: a single shared classifier head trained across all domains, and a set of domain-specific heads, which is trained per domain. \cref{fig:ptm} shows the accuracy (per-domain heatmap) on all domains after training each domain. The entry $t{\rightarrow}k$ measures performance on domain $k$ after the stream has reached domain $t$.

The shared classifier exposes all domains to the same decision space, which encourages transfer but also makes the head vulnerable to forgetting and recency bias, for example, the first-domain accuracy drops from $27.5$ to $8.72$. Domain-specific heads reduce this interference, but they learn separate classifiers and, therefore, cannot share class-level evidence across domains which limits overall accuracy. Together, these failure modes motivate a new routing-based adaptation strategy that mitigates forgetting while preserving reusable structure across domains.

%These two failure modes point to the central design question of the paper: the important choice is not simply whether to share parameters, but at what semantic granularity parameters should be shared and updated during the stream.

We perform a gradient alignment diagnostic to test whether semantic groups can serve as useful units for this plasticity. We freeze an ImageNet-pretrained ResNet-18 encoder and train a small linear classifier on an anchor class pair $A$ from one semantic group. At the resulting classifier weights $\theta_A$, we compute the average mini-batch gradients for the anchor pair $A$, a second pair $B$ from the same semantic group, and a pair $C$ from a different group. We then measure whether the anchor update is more compatible with the within-group update than with the cross-group update:

\begin{equation*}
\Delta_{\mathrm{grad}}
=
\cos(g_A,g_B)-\cos(g_A,g_C),
\qquad
g_X=\nabla_\theta \ell_X(\theta_A).
\end{equation*}

% \begin{equation*}
% \Delta_{\mathrm{grad}}
% =
% \cos \bigl( \nabla_\theta \ell_A(\theta_A), \nabla_\theta \ell_B(\theta_A) \bigr)
% -
% \cos \bigl( \nabla_\theta \ell_A(\theta_A), \nabla_\theta \ell_C(\theta_A) \bigr).
% \end{equation*}

A positive value indicates that the within-group update is better aligned with the anchor update than the cross-group update. Fig.~\ref{fig:sim} shows consistently positive $\Delta_{\mathrm{grad}}$, suggesting that semantically related classes induce more compatible gradient directions than unrelated classes. 
This view is also consistent with semantic memory in humans, where knowledge is organized through relationships between concepts rather than isolated observations alone \cite{binder2011neurobiology, tulving1972episodic}. We use this principle as motivation for a computational design in which related classes share adaptation pathways, while unrelated classes are protected from unnecessary update interference.

\begin{figure*}[t] 
\begin{center}
\includegraphics[width=\linewidth]{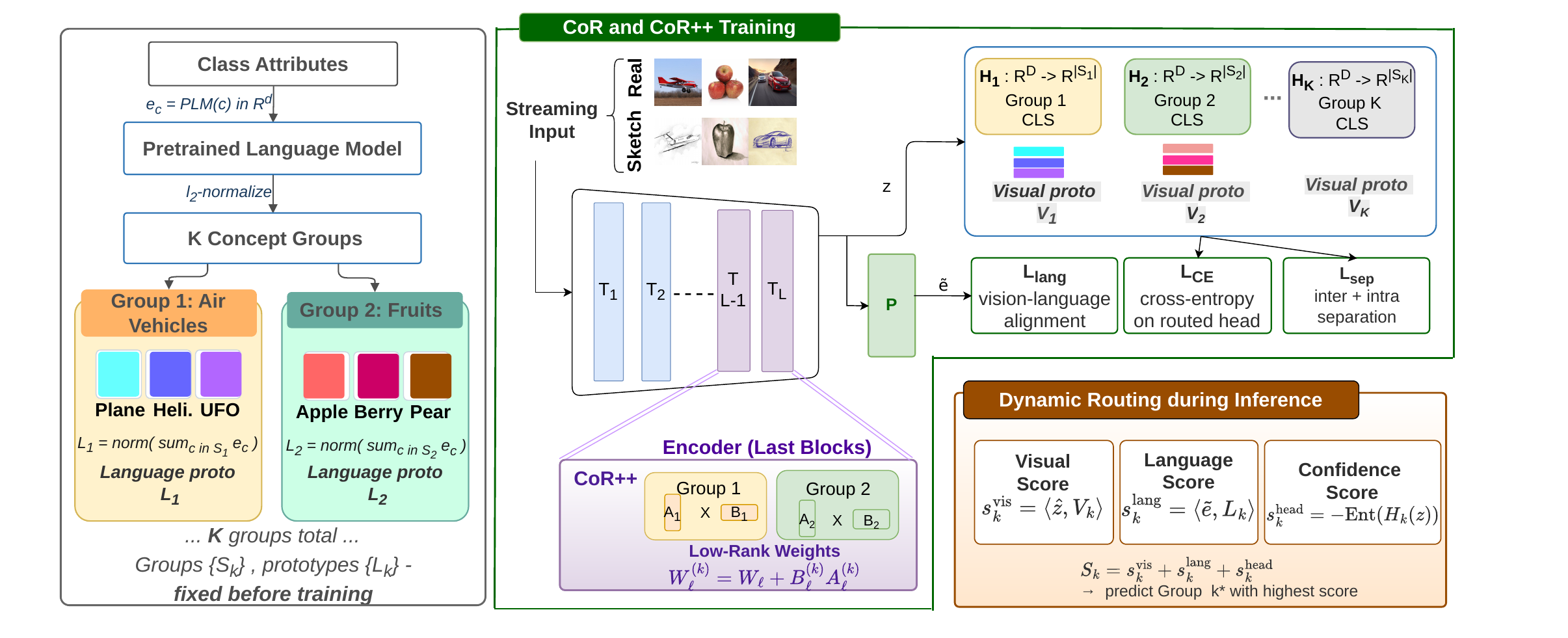}
\caption{Overview of Concept Routing for online Domain-IL. First, class attributes are embedded by a pretrained language model and clustered into $K$ concept groups; During training cross-entropy, language anchoring, and separation losses train the assigned head for that sample. CoR++ additionally trains group-conditioned low-rank weights in the encoder tail. At inference, CoR scores each group by visual similarity, language similarity, and head confidence, and routes to the highest-scoring group head for prediction.}
\label{fig:method2}
\end{center}
\end{figure*}

\subsection{Problem Setup}
\label{sec:problem-setup}

We study online Domain-Incremental Learning, where the label space remains fixed while the input distribution changes across domains. Let $\mathcal{C}=\{c_1,\dots,c_M\}$ denote the shared class set. We observe a sequence of domains $\{\mathcal{D}_t\}_{t=1}^{T}$, where each domain induces a different distribution over inputs while sharing the same label space. At domain $t$, the training stream is
\[
\mathcal{T}_t=\{(x_i^{(t)},y_i^{(t)})\}_{i=1}^{N_t}, \qquad y_i^{(t)}\in\mathcal{C}.
\]
Each sample is used once and domain identity is available only at training stage and is not used at inference. As is standard in Domain-IL, the class set is known before the stream begins. The objective is to adapt a pretrained vision model under this stream while maintaining performance on all seen domains.
Let $f:\mathbb{R}^{H\times W\times 3}\to\mathbb{R}^{D}$ be a pretrained vision encoder and $z=f(x)$ be the visual feature for an input $x$ (Figure~\ref{fig:method2}).
%CoR uses this encoder as a fixed feature extractor. CoR++ adds a small amount of group-conditioned encoder-tail plasticity, described in Sec.~\ref{sec:corpp}. In both cases, concept groups define the adaptation pathways that receive updates.

\subsection{Language-Induced Concept Groups}
\label{sec:concept-groups}

{In Domain-IL, visual appearance shifts across domains while class semantics remain stable. Language embeddings provide a domain-agnostic prior over class relatedness. A concept group is a set of semantically related classes sharing visual and linguistic attributes across all domains.}
Concept Routing first constructs a domain-agnostic organization of the label space. For each class attribute $c\in\mathcal{C}$, we obtain a language embedding from a pretrained language model, $e_c = \mathrm{PLM}(c)\in\mathbb{R}^{d}$.
Clustering the embeddings $\{e_c\}_{c\in\mathcal{C}}$ gives $K$ disjoint concept groups $\{\mathcal{S}_1,\dots,\mathcal{S}_K\}$ and a class-to-group map
\begin{equation}
g:\mathcal{C}\rightarrow\{1,\dots,K\}, \qquad
g(c)=k \iff c\in \mathcal{S}_k.
\label{eq:group-map}
\end{equation}
The groups are computed once before online training and remain fixed as the domains arrive. This fixed structure allows the model to reuse concept-level pathways across domains without increasing capacity as the number of domains grows.

For each concept group, we also store language prototype,
\begin{equation}
L_k =
\mathrm{normalize}
\left(
\frac{1}{|\mathcal{S}_k|}
\sum_{c\in\mathcal{S}_k} e_c
\right)
\in\mathbb{R}^{d}.
\label{eq:language-prototype}
\end{equation}
These prototypes provide a stable semantic reference for language anchoring during routing in inference.

\subsection{Concept-Routed Heads}
\label{sec:routed-heads}

CoR instantiates one lightweight classifier head for each concept group. For group $k$, the head maps visual features to logits over the classes in that group,
\begin{equation}
H_k:\mathbb{R}^{D}\rightarrow \mathbb{R}^{|\mathcal{S}_k|}.
\label{eq:head-def}
\end{equation}

Given a labeled training sample $(x,y)$, CoR computes $z=f(x)$ and updates only the head associated with the true class group $g(y)$. The routed logits are
$o_y = H_{g(y)}(z)$.
Let $\mathrm{i}(y;\mathcal{S}_{g(y)})$ be the local index of class $y$ within its concept group. The routed classification loss is
\begin{equation}
\mathcal{L}_{\mathrm{CE}}
=
-\log
\frac{
\exp\bigl([H_{g(y)}(z)]_{\mathrm{i}(y;\mathcal{S}_{g(y)})}\bigr)
}{
\sum_{c\in \mathcal{S}_{g(y)}}
\exp\bigl([H_{g(y)}(z)]_{\mathrm{i}(c;\mathcal{S}_{g(y)})}\bigr)
}.
\label{eq:ce-loss}
\end{equation}
Classes in same group share a concept pathway across domains, while unrelated classes update separate, independent pathways.

\subsection{Language Anchoring and Separation}
\label{sec:losses}

The CoR heads localize classifier updates, but inference still requires a way to compare the input with the fixed semantic groups. A routing score based on $L_k$ would remain stable as new domains arrive. However $L_k$ lives in language embedding space $\mathbb{R}^d$ while the encoder produces features $z \in \mathbb{R}^D$ in visual space. We learn a small projection $P \in \mathbb{R}^{d \times D}$ to map visual features into language space, $\tilde{e} = \mathrm{normalize}(Pz)$. 

The language anchoring loss aligns each visual sample with the prototype of its concept group,
\begin{equation}
\mathcal{L}_{\mathrm{lang}}
=
-\log
\frac{
\exp\bigl(\langle \tilde e, L_{g(y)} \rangle\bigr)
}{
\sum_{k=1}^{K}
\exp\bigl(\langle \tilde e, L_k \rangle\bigr)
}.
\label{eq:language-loss}
\end{equation}

The encoder feature $z$ is fixed but the projection learns how to map this feature into the semantic group space. 
For $P$ to consistently satisfy $\tilde{e} \approx L_{g(y)}$ across all domains, it must project out the domain-specific directions in $z$ and preserve the semantic ones. Hence, this loss gives the dynamic router a semantic signal that is not tied to a particular domain. 

We also use a separation loss to reduce redundancy across concept pathways and within each concept head. For any normalized set of vectors $\mathcal{V}=\{v_i\}_{i=1}^{m}$, define
\begin{equation}
\mathrm{sep}(\mathcal{V})=
\frac{1}{m(m-1)}
\sum_{i\neq j} (v_i^\top v_j)^2.
\label{eq:sep-def}
\end{equation}
Let the normalized mini-batch mean be $\hat\mu_k$ and $\hat w_{k,i}$ denote the normalized weight vector for the $i$-th class in head $H_k$. The separation objective is
\begin{equation}
\mathcal{L}_{\mathrm{sep}}
=
\mathrm{sep}\bigl(\{\hat\mu_k\}_{k=1}^{K}\bigr)
+
\frac{1}{K}
\sum_{k=1}^{K}
\mathrm{sep}\bigl(\{\hat w_{k,i}\}_{i=1}^{|\mathcal{S}_k|}\bigr).
\label{eq:sep-loss}
\end{equation}
The first term separates group-level feature means. The second term de-correlates class directions inside each concept head. The full CoR objective is
\begin{equation}
\mathcal{L}
=
\mathcal{L}_{\mathrm{CE}}
+
\lambda_{\mathrm{lang}}\mathcal{L}_{\mathrm{lang}}
+
\lambda_{\mathrm{sep}}\mathcal{L}_{\mathrm{sep}}.
\label{eq:total-loss}
\end{equation}

\subsection{CoR++ for Controlled Encoder Plasticity}
\label{sec:corpp}

CoR adapts only concept heads and the visual-to-language projection. This is efficient, but a frozen encoder may limit performance under large domain shifts. CoR++ keeps the concept-routing structure and adds group-conditioned low-rank updates in the final encoder layers, giving the model controlled feature plasticity while keeping most pretrained weights fixed.

For an instrumented encoder weight $W_\ell\in\mathbb{R}^{m\times n}$ at layer $\ell$, CoR++ uses one low-rank update per concept group,
\begin{equation}
W_\ell^{(k)} = W_\ell + B_\ell^{(k)} A_\ell^{(k)}.
\label{eq:lora-update}
\end{equation}
\[
B_\ell^{(k)}\in\mathbb{R}^{m\times r}, \qquad A_\ell^{(k)}\in\mathbb{R}^{r\times n}.
\]
The rank $r$ is much smaller than $\min(m,n)$, so each update adds limited capacity \cite{hu2022lora}. During training, a sample from class $y$ activates the low-rank parameters for group $g(y)$. During inference, the selected group activates the corresponding low-rank path. In our implementation, ResNet models update the final residual stage, and ViT models update the final transformer block. This creates a higher-plasticity variant without full fine-tuning of the encoder.

\subsection{Dynamic Routing}
\label{sec:dynamic-routing}

In inference, the true group is unknown, and domain identity is unavailable. CoR therefore maintains routing evidence for each concept group and selects the most likely group for each test input.
For each group $k$, we maintain a visual prototype $V_k$ of normalized features assigned to that group during training. If a sample with label $y$ belongs to group $k=g(y)$, the prototype is updated as
\begin{equation}
V_k \leftarrow
\mathrm{normalize}
\left(
\frac{n_k V_k + \hat z}{n_k+1}
\right),
\qquad
n_k \leftarrow n_k+1,
\label{eq:visual-prototype-update}
\end{equation}
where $\hat z=z/\|z\|_2$ and $n_k$ is the number of samples used for group $k$. These visual prototypes capture the evolving feature distribution, while the fixed language prototypes provide a stable semantic reference.

For a test sample $x$, CoR computes $z=f(x)$, $\hat z=z/\|z\|_2$, and $\tilde e=\mathrm{normalize}(Pz)$. Each group receives a visual score, a language score, and a head-confidence score (The head-confidence score is higher when a concept head produces a lower-entropy prediction).
\begin{align}
s_k^{\mathrm{vis}} &= \langle \hat z, V_k \rangle, \label{eq:score-vis}\\
s_k^{\mathrm{lang}} &= \langle \tilde e, L_k \rangle, \label{eq:score-lang}\\
s_k^{\mathrm{head}} &= -\mathcal{H}\bigl(\mathrm{softmax}(H_k(z))\bigr). \label{eq:score-head}
\end{align}

% To make the branches comparable, each score type is standardized across groups using its mean $\mu^{r}=\frac{1}{K}\sum_k s_k^{r}$ and standard deviation $\sigma^{r}$,
% \begin{equation}
% \bar s_k^{r}
% =
% \frac{s_k^{r}-\mu^{r}}{\sigma^{r}+\epsilon},
% \qquad
% r\in\{\mathrm{vis},\mathrm{lang},\mathrm{head}\}.
% \label{eq:score-standardize}
% \end{equation}
% The final routing score is
% \begin{equation}
% S_k
% =
% \alpha_{\mathrm{vis}}\bar s_k^{\mathrm{vis}}
% +
% \alpha_{\mathrm{lang}}\bar s_k^{\mathrm{lang}}
% +
% \alpha_{\mathrm{head}}\bar s_k^{\mathrm{head}},
% \qquad
% \sum_r \alpha_r = 1.
% \label{eq:score-fusion}
% \end{equation}

No single routing signal is reliable across all conditions. Combining all three provides complementary evidence where their failure modes do not coincide, so the fused score is more robust than any signal alone.
Hence, we fuse all scores $S_k$ and CoR routes the sample to $\hat g=\arg\max_k S_k$ and predicts with $H_{\hat g}$.

% Oracle routing, which uses the true group $g(y)$, is reported only as an upper bound. The gap between oracle and dynamic routing measures the cost of ID-free routing, and we analyze this gap in the experiments.

\section{Experimental Setup}
\begin{table*}[t]
\caption{{Online Domain-IL with ResNet-18 on DN4IL and Office-Home. Scratch and PTM rows update the full backbone; CoR freezes the pretrained encoder and trains only concept router heads. $^{\dagger}$ denotes replay.  Oracle uses the true concept group (upper bound only). Forgtting (FRG) and Backward Transfer (BWT) also reported. Averaged over three seeds.}}
\label{tbl:r18-res}
\setlength{\tabcolsep}{3.5pt}
\begin{center}
\begin{small}
\begin{tabular}{l l c cccc cccc}
\toprule        
\multirow{2}{*}{Backbone}
& \multirow{2}{*}{Method}
& \multirow{2}{*}{\shortstack{Trainable\\Params}}
& \multicolumn{4}{c}{DN4IL}
& \multicolumn{4}{c}{Office-Home} \\
\cmidrule(lr){4-7}\cmidrule(lr){8-11}
& & & $Acc$ & $AAA$ & {$FRG{\downarrow}$} & {$BWT{\uparrow}$} & $Acc$ & $AAA$ & {$FRG{\downarrow}$} & {$BWT{\uparrow}$} \\
\midrule
\multirow{4}{*}{Scratch}
& SGD & \multirow{4}{*}{\shortstack{11.23M /\\11.21M}} & 6.32{\scriptsize$\pm$1.86} & 6.23{\scriptsize$\pm$0.48} & {5.1} & {$-$4.7} & 4.03{\scriptsize$\pm$0.61} & 3.69{\scriptsize$\pm$0.22} & {1.0} & {$-$0.4} \\
& oEWC  \cite{ewc} & & 6.84{\scriptsize$\pm$0.32} & 4.76{\scriptsize$\pm$0.08} & 3.4 & $-$3.2 & 4.25{\scriptsize$\pm$0.51} & 3.57{\scriptsize$\pm$0.19} & 0.7 & $-$0.2 \\
& SI \cite{si} & & 7.14{\scriptsize$\pm$0.72} & 6.26{\scriptsize$\pm$0.32} & 4.9 & $-$4.6 & 4.61{\scriptsize$\pm$0.80} & 3.43{\scriptsize$\pm$0.54} & 0.2 & $+$0.7 \\
& ER\text{-}ACE$^{\dagger}$  \cite{caccia2021new} & & 5.12{\scriptsize$\pm$0.49} & 4.85{\scriptsize$\pm$0.51} & 1.8 & {$-$1.6} & 3.11{\scriptsize$\pm$0.93} & 3.55{\scriptsize$\pm$0.52} & 0.8 & $+$1.3 \\                 
\midrule 
\multirow{4}{*}{PTM}
& SGD & \multirow{4}{*}{\shortstack{11.23M /\\11.21M}} & 14.97{\scriptsize$\pm$0.58} & 22.32{\scriptsize$\pm$0.29} & 23.1 & $-18.6$ & 45.96{\scriptsize$\pm$0.48} & 37.96{\scriptsize$\pm$2.32} & 3.4 & $+0.1$ \\
& oEWC \cite{ewc} & & 12.54{\scriptsize$\pm$1.35} & 17.95{\scriptsize$\pm$0.59} & 17.1 & $-16.5$ & 48.84{\scriptsize$\pm$2.71} & 41.29{\scriptsize$\pm$2.40} & 3.2 & $-2.3$ \\
& SI \cite{si} &
& 17.97{\scriptsize$\pm$1.06} & 24.99{\scriptsize$\pm$1.52} & 22.3 & $-22.3$
& 46.72{\scriptsize$\pm$1.43} & 38.50{\scriptsize$\pm$1.91} & 5.2 & $-2.3$ \\
& ER\text{-}ACE$^{\dagger}$ \cite{caccia2021new} &
& 19.69{\scriptsize$\pm$0.53} & 24.31{\scriptsize$\pm$0.49} &  7.1 & $-3.7$
& 50.30{\scriptsize$\pm$0.59} & 34.55{\scriptsize$\pm$0.82} & {0.2} & {$+$11.4} \\
\midrule        
\multirow{4}{*}{PTM frozen}
& CoR [Oracle] &
& 36.66{\scriptsize$\pm$0.25} & 44.93{\scriptsize$\pm$0.22} &  & 
& 74.50{\scriptsize$\pm$0.04} & 70.33{\scriptsize$\pm$0.91} & &  \\
& CoR++ [Oracle] &
& 49.30{\scriptsize$\pm$0.10} & 53.01{\scriptsize$\pm$0.42} &  & 
& 81.21{\scriptsize$\pm$0.01} & 72.41{\scriptsize$\pm$0.75} & &  \\
& CoR & 313K\,/\,296K
& \textbf{20.45{\scriptsize$\pm$0.30}} & \textbf{26.09{\scriptsize$\pm$0.30}} &  4.0 & $-4.0$
& \textbf{60.32{\scriptsize$\pm$0.30}} & \textbf{57.71{\scriptsize$\pm$0.42}} & 0.7 & $+4.5$ \\
& CoR++ & 4.0M\,/\,3.65M
& \textbf{29.83{\scriptsize$\pm$0.30}} & \textbf{35.90{\scriptsize$\pm$0.24}} & \textbf{1.7} & \textbf{$-$1.2}& \textbf{69.60{\scriptsize$\pm$0.35}} & \textbf{64.12{\scriptsize$\pm$0.41}} & \textbf{0.1} & \textbf{$+$12.2} \\
\bottomrule
\end{tabular}
\end{small}
\end{center}    
\end{table*}

We evaluate Concept Routing in online Domain-IL, where domains arrive sequentially, each sample is used once, and inference does not use domain identity. Our benchmarks cover DN4IL \cite{gowda2024dual} (six domains, 40 classes), DomainNet \cite{peng2019moment} (six domains, 345 classes), Office-Home \cite{venkateswara2017deep} (four domains, 65 classes), and CORe50 \cite{lomonaco2017core50} (eight training sessions, 50 classes). Unless otherwise stated, we report the mean and standard deviation over three seeds. We evaluate on both CNN and transformer architectures using ImageNet-1K pretrained ResNet-18 and ViT-B/16 backbones \cite{russakovsky2015imagenet}. 
%CoR freezes the vision encoder and trains only the concept heads and the vision-to-language projection. CoR++ additionally applies group-conditioned low-rank updates in the encoder tail. 
{Concept groups and language prototypes are constructed once before the stream by clustering text embeddings of short class descriptions. We use CLIP ViT-B/32 as the PLM. We use $K{=}16$ for DN4IL, $K{=}20$ for Office-Home, $K{=}29$ for DomainNet, and $K{=}10$ for CORe50. For example, DN4IL groups airplanes, helicopters, and flying saucers into an aerial-vehicle concept group. The full group lists are in the Appendix.}

\begin{figure}[!ht]
\begin{center}
\includegraphics[width=0.9\linewidth]{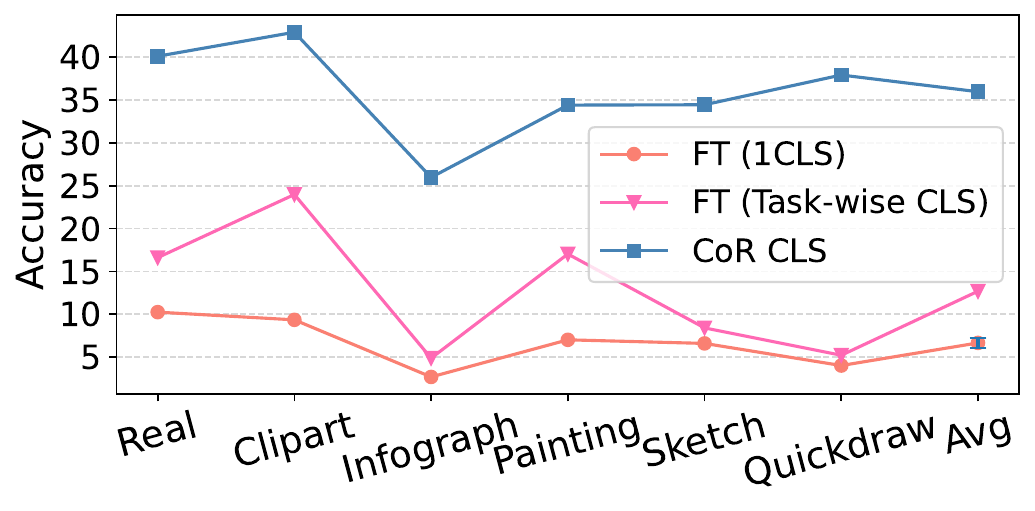}
\caption{CoR is compared with a single shared classifier and domain-specific classifiers on ResNet18-DN4IL.}
\label{fig:dn4il}
\end{center}
\end{figure}

We compare against online CL methods oEWC \cite{ewc}, SI \cite{si}, and ER-ACE \cite{caccia2021new}, and PTM-based methods MEMO \cite{zhoumodel}, SimpleCIL \cite{zhou2025revisiting}, EASE \cite{zhou2024expandable}, and prompt-based methods L2P \cite{wang2022learning}, DualPrompt \cite{wang2022dualprompt}, CodaPrompt, S-Prompts \cite{wang2022s} and consolidation-based DCE \cite{dce}. We report three variants of our method:
\textbf{CoR[Oracle]}: evaluated with the ground-truth concept group;
\textbf{CoR}: dynamic ID-free routing at inference;
\textbf{CoR++}: CoR with additional low-rank encoder updates.

\textbf{Metrics.}
Let $T$ be the number of domains and let $a_{t\rightarrow k}$ denote the accuracy on domain $k$ after training on domain $t$. At each stage, the average accuracy over domains seen so far is
$A_t=\frac{1}{t}\sum_{k=1}^{t} a_{t\rightarrow k}$.
We report final accuracy $Acc=A_T$ and Averaged Anytime Accuracy,
\begin{equation}
AAA=\frac{1}{T}\sum_{t=1}^{T} A_t.
\end{equation}
Thus, $Acc$ measures final retention after the stream, while $AAA$ rewards methods that learn useful representations early and maintain them throughout training \cite{caccia2021new}.
{ We also report two metrics Forgetting (FRG) and Backward Transfer (BWT), using $a_{k,k}$ for accuracy right after training task $k$ and $a_{T,k}$ for accuracy at end of stream:}
\blue{$BWT = \frac{1}{T-1}\sum_{k=1}^{T-1}\bigl(a_{T,k} - a_{k,k}\bigr)$;}
\blue{$FRG = \frac{1}{T-1}\sum_{k=1}^{T-1}\max\bigl(0,\; a_{k,k} - a_{T,k}\bigr).$}

%BWT < 0$ indicates catastrophic forgetting; $FRG \geq 0$ measures average peak accuracy drop.}

\section{Results}

\subsection{Concept Routing Validation}
On DN4IL with a pretrained ResNet-18, we compare three designs: a single shared classifier, domain-specific classifiers with oracle domain identity, and CoR with concept-specific classifier heads. Figure~\ref{fig:dn4il} reports per-domain and final average accuracy after completing the stream. The shared classifier is vulnerable to recency bias, while domain-specific classifiers isolate domains but do not share class evidence across them. CoR achieves stronger per-domain and average accuracy, which supports the central claim that concept-level pathways provide a useful middle ground between global updates and domain-specific isolation.

\begin{table*}[t]
\caption{Comparison on ViT-B/16 on three datasets, Office-Home (OH), DomainNet (DN), and
   CORe50 (C50). The upper block reports relaxed protocols, including replay, multi-epoch training ($20$), or multi-stage training. The online block reports one epoch results.$^{\dagger}$ denotes replay. $^{\ddagger}$ uses a CLIP backbone (149.7M parameters) in  
  place of ViT-B/16.}
\label{tbl:vit-combined-reference}
\begin{center}
\begin{small}
\begin{tabular}{l c cc cc cc}
\toprule
\multirow{2}{*}{Method}
& \multirow{2}{*}{\shortstack{Params (M)\\OH\,/\,DN\,/\,C50}}
& \multicolumn{2}{c}{Office-Home}
& \multicolumn{2}{c}{DomainNet}
& \multicolumn{2}{c}{CORe50} \\
% \cmidrule(lr){4-5}\cmidrule(lr){6-7}\cmidrule(lr){8-9}
& & $Acc$ & $AAA$ & $Acc$ & $AAA$ & $Acc$ & $AAA$ \\
\midrule
\multicolumn{8}{l}{\textit{\small Multi-epoch, or multi-stage training}} \\
\midrule
MEMO$^{\dagger}$ {\scriptsize [ICLR'23]} \cite{zhoumodel} & 87 & 63.1\se{1.8} & 71.2\se{2.7} & \underline{56.4\se{5.2}} & \underline{55.5\se{1.4}} & 68.2\se{2.4} & 64.8\se{3.1} \\
% & L2P \cite{wang2022learning} & 0.25\,/\,1.6\,/\,0.08 & 80.0\se{1.29} & 78.7\se{4.19} & 45.2\se{2.83} & 48.5\se{4.10} & 81.7\se{0.51} & 72.3\se{0.35} \\
% & DualPrompt \cite{wang2022dualprompt} & 0.30\,/\,1.7\,/\,0.14 & 79.1\se{0.14} & 77.2\se{3.81} & 50.9\se{3.17} & 52.3\se{3.35} & 71.3\se{1.06} & 77.7\se{0.89} \\
% & CodaPrompt & 3.4\,/\,4.7\,/\,3.2 & 85.1\se{0.34} & 84.7\se{2.94} & 60.0\se{0.88} & 59.9\se{4.49} & 91.6\se{0.69} & 87.9\se{0.41} \\
% & S-Prompts \cite{wang2022s} & 0.02\,/\,0.02\,/\,0.02 & 80.5\se{0.21} & 81.5\se{3.17} & 57.5\se{0.90} & 59.0\se{4.57} & 83.4\se{0.70} & 82.0\se{0.57} \\
EASE {\scriptsize [CVPR'24]} \cite{zhou2024expandable} & 4.9\,/\,8.7\,/\,9.8 & 76.3\se{2.1} & 78.2\se{3.5} & 43.7\se{1.7} & 50.5\se{2.2} & \underline{86.3\se{1.2}} & \underline{83.7\se{0.1}} \\
SimpleCIL {\scriptsize [IJCV'25]} \cite{zhou2025revisiting} & 87 & 76.2\se{0.0} & 75.7\se{5.0} & 44.1\se{0.0} & 43.0\se{4.8} & 74.8\se{0.0} & 70.9\se{0.7} \\
% \textcolor{blue}{DUCT {\scriptsize [CVPR'25]}}\cite{duct} & 91 & \underline{86.9\se{0.0}} & \underline{86.2\se{2.9}} & \underline{67.0\se{1.3}} & \underline{67.2\se{3.7}} & \underline{94.5\se{0.3}} & \underline{92.0\se{0.1}} \\
% % & DCE {\scriptsize [ICML'25]} \cite{dce} & 3.0\,/\,3.4\,/\,3.0 & 84.4\se{0.2} & 84.6\se{3.0} & 63.5\se{0.5} & 64.3\se{5.0} & 65.8\se{0.9} & 62.7\se{2.2} \\
% \textcolor{blue}{DUCT-r {\scriptsize [CVPR'25]}} \cite{duct} & 91 & 70.21\se{0.04} & 61.41\se{0.05} & \textcolor{red}{64.22} & \textcolor{red}{65.24} & 82.61\se{0.07} & 78.75 \se{0.21}\\
% \textcolor{blue}{SOYO{\scriptsize [CVPR'25]}} \cite{wang2025boosting} &  & - & - & \textbf{66.73} & \textbf{66.96} & 67.55 & 66.95 \\
\midrule
\multicolumn{8}{l}{\textit{\small Online (1 epoch)}} \\
\midrule
L2P {\scriptsize [CVPR'22]} \cite{wang2022learning} & 0.25\,/\,1.6\,/\,0.4 & 60.14 \se{0.04} & 55.34\se{0.49} & 50.13 \se{0.03} & 50.87 \se{0.08} & 75.61 \se{0.66}& 74.30 \se{1.0} \\
DualPrompt {\scriptsize [ECCV'22]} \cite{wang2022dualprompt} & 0.30\,/\,1.8\,/\,0.7 & 60.63\se{0.1} & 54.79\se{0.2} & 41.54\se{0.0} & 48.65\se{0.2} & {72.93\se{0.8}} & 70.00\se{0.3}  \\
S-iPrompt$^{\ddagger}$ {\scriptsize [NeurIPS'22]} \cite{wang2022s} & 0.1\,/\,0.2\,/\,0.1 & 73.17\se{0.53} & 72.12\se{0.63} & 52.33\se{0.02} & 47.18\se{0.04} & 52.83\se{4.16} & 47.89\se{2.95} \\
CodaPrompt {\scriptsize [CVPR'23]} \cite{smith2023coda} & 3.4\,/\,4.7\,/\,3.2 & 63.82\se{2.01} & 57.52\se{2.27} &45.13\se{0.17} & 49.48\se{0.06} & 77.06\se{0.01} & 78.86 \se{0.01} \\
DCE {\scriptsize [ICML'25]} \cite{dce} & 3.0\,/\,3.4\,/\,3.0 & 65.35\se{0.82} & 53.25\se{0.94} & 52.35\se{0.11} & 50.93\se{0.10} & 74.45\se{0.48} & 59.89\se{0.58} \\
\midrule
CoR [Oracle] &  & 88.2\se{0.1} & 85.6\se{0.2} & 62.32\se{0.8} & 63.03\se{0.2} & 90.1\se{0.3} & 86.7\se{0.1} \\
CoR++ [Oracle] &  & 89.2\se{0.1} & 86.4\se{0.1} & 65.85\se{0.9} & 64.75\se{0.4} & 91.9\se{0.2} & 87.5\se{0.1} \\
CoR & 0.4\,/\,0.9\,/\,0.4 & \textbf{80.1\se{0.1}} & \textbf{77.8\se{0.8}} & \textbf{52.71\se{0.4}} & \textbf{52.50\se{0.3}} & \textbf{84.8\se{0.5}} & \textbf{81.1\se{0.4}} \\
CoR++ & 1.2\,/\,4.5\,/\,0.8 & \textbf{81.8\se{0.65}} & \textbf{78.2\se{0.37}} &  \textbf{55.11\se{0.79}} &  \textbf{53.20\se{0.24}} &  \textbf{85.8\se{0.09}} & \textbf{82.1\se{0.14}} \\
\bottomrule
\end{tabular}
\end{small}
\end{center}
\end{table*}

\subsection{SOTA Comparisons}

% The online Domain-IL setting allows each sample to be seen exactly once per domain, with no domain identity available at inference. 
We evaluate CoR and CoR++ at online Domain-IL evaluation setting on both CNN and transformer architectures. Table~\ref{tbl:r18-res} presents results on DN4IL and OfficeHome under three training regimes: (i) \textit{Scratch}— full training from randomly initialized weights, (ii) \textit{PTM}—full fine-tuning of a pre-trained encoder, and (iii) \textit{PTM-Frozen} (ours)—freezing the encoder and training only lightweight concept router heads. 
From-scratch training collapses under domain shift regardless of regularization strategy. Full PTM fine-tuning recovers substantially, but updating all parameters through a shared classifier remains susceptible to cross-domain interference.  Despite training only $\sim300K$ parameters ($>30\times$ fewer than FT), CoR achieves large gains in both average and anytime accuracy across all the other online CL methods. 

Table~\ref{tbl:vit-combined-reference} extends the comparison to ViT-B/16, on three datasets - OfficeHome, DomainNet and CORe50. We compare against PTM-based CL methods and most of these techniques typically operate under relaxed training budgets, allow replay (marked with $\dagger$), and are often not tested on Domain-IL settings. On the Online setting, CoR and CoR++ achieves the best results across all three benchmarks. On office-home CoR uses $0.6$M trainable parameters, compared to $3$M for DCE . CoR also shows strong performance against all prompt-based methods demonstrating that semantic concept routing provides a stronger inductive bias than attention-prompt retrieval alone. S-iPrompt relies on a bigger CLIP backbone ($149.7$M parameters) compared to others. The multi-epoch/stage block methods train for $15-30$ epochs per domain, which is a different and more expensive regime.

Under the online protocol, concept-level routing provides strong accuracy with no replay, no domain identity at inference, and a much smaller trainable footprint than full-backbone adaptation. Our concept routers leverage the rich, transferable features of the frozen encoder and update only lightweight, concept-specific heads—preserving general representations, limiting forgetting, and allowing each head to specialize to its region of the decision space.
% The upper block of Table~\ref{tbl:vit-combined-reference} provides multi-epoch literature context. This distinction is important because multi-epoch methods can repeatedly optimize prompts, experts, or backbone parameters within a domain, while the online setting allows only a single pass. DUCT remains a strong reference point under its intended training regime. CoR is not positioned as a replacement for every multi-epoch consolidation method. Instead, the evidence supports a more specific conclusion. 
% When the evaluation contract is single-pass, replay-free, and ID-free at inference, routing plasticity through semantic concepts is an efficient and competitive design.

\subsection{Ablation and Additional Analyses}

% \begin{table*}[t]
% \caption{\blue{Ablations on ResNet-18 DN4IL. \textit{Left}: Training loss components. \textit{Right}: Routing ablation. Text-encoder and clustering ablations in Appendix.}}
% \label{tbl:all_abl}
% \begin{center}
% \begin{small}
% \begin{tabular}{l cccc c ccccccc}
% \toprule
% \multirow{2}{*}{Method}
% & \multicolumn{4}{c}{Loss ablation}
% & \phantom{x}
% & \multicolumn{7}{c}{Routing signal (ClsAcc\%)} \\
% \cmidrule(lr){2-5}\cmidrule(lr){7-13}
% & CE & $+$sep & $+$lang & Full & & Vis & Lang & Head & V+L & V+H & L+H & Full \\
% \midrule
% CoR   & 15.31 & 16.21 & 19.81 & 20.45 & & 12.2 & 11.2 & 4.4 & \textbf{16.0} & 9.5 & 8.2 & 12.6 \\
% CoR++ & 20.64 & 22.64 & 27.98 & 29.83 & & {---} & {---} & {---} & {---} & {---} & {---} & {---} \\
% \bottomrule
% \end{tabular}
% \end{small}
% \end{center}
% \end{table*}

\begin{figure*}[t]
\begin{center}
\includegraphics[width=0.65\linewidth]{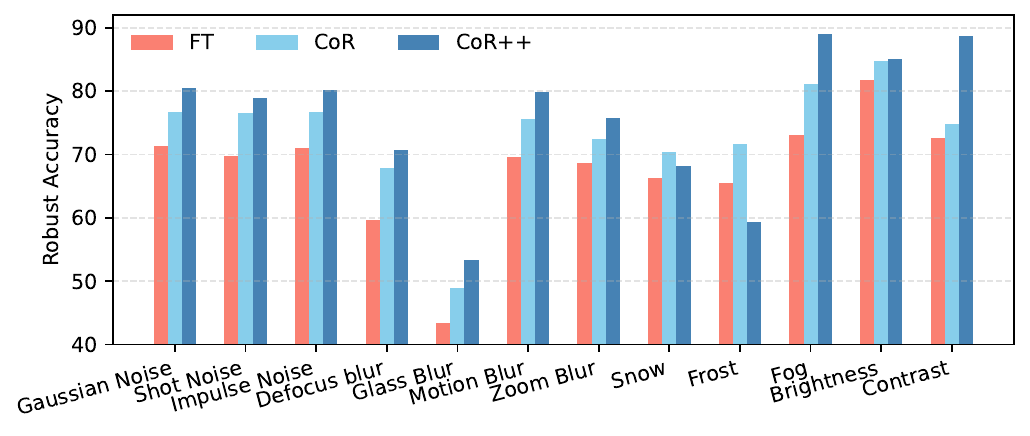}
\caption{Robustness to corruptions on Office-Home with ViT-B/16.}
\label{fig:corrupt}
\end{center}
\end{figure*}

\begin{table*}[t]
\caption{{Ablations on ResNet-18 DN4IL with $K{=}16$. The table isolates the training losses, text encoder, and clustering procedure. }}
\label{tbl:all_abl}
\begin{center}
\begin{small}
\begin{tabular}{l cccc ccc cc}
\toprule
\multirow{2}{*}{Method}
& \multicolumn{4}{c}{Loss ablation}
& \multicolumn{3}{c}{Text encoder}
& \multicolumn{2}{c}{Clustering} \\
\cmidrule(lr){2-5}\cmidrule(lr){6-8}\cmidrule(lr){9-10}
& CE & +sep & +lang & +lang+sep & CLIP & BERT & SBERT & K-means & GMM \\
\midrule
CoR [Ours] & 15.31 & 16.21 & 19.81 & 20.45 & 20.45 & 19.20 & 19.87 & 20.45 & 19.98 \\
CoR++ [Ours] & 20.64 & 22.64 & 27.98 & 29.83 & 29.83 & 27.50 & 28.38 & 29.83 & 28.96 \\
\bottomrule
\end{tabular}
\end{small}
\end{center}
\end{table*}

\begin{table*}[!ht]
\caption{{Routing signal ablation on ViT-B/16 Office-Home.}}
\label{tab:routing-ablation}
\begin{center}
\begin{small}
\setlength{\tabcolsep}{5pt}
\begin{tabular}{l ccccccc}
\toprule
& Vis & Lang & Head & \shortstack{Vis\\+Lang} & \shortstack{Vis\\+Head} & \shortstack{Lang\\+Head} &
\textbf{Full} \\
\midrule
RouteAcc (\%) & 83.4 & 83.5 & 65.9 & 83.7 & 77.8 & 80.7 & \textbf{84.0} \\
ClsAcc (\%)   & 76.7 & 76.9 & 62.0 & 78.7 & 72.0 & 74.4 & \textbf{80.1} \\
\bottomrule
\end{tabular}
\end{small}
\end{center}    
\end{table*}

% \begin{table}[]
% \caption{\blue{Routing and Classification Accuracy and routing ablation analysis.}}
% \label{tab-app:rout}
% \begin{center}
% \begin{small}
% \begin{tabular}{l rr rr}
% \toprule
%  & \multicolumn{2}{c}{R18-OH} & \multicolumn{2}{c}{ViT-OH}\\
%  & Routing & Cls & Routing & Cls \\
% \midrule
% % Oracle (ceiling) & 100.0 & 74.0 & 100.0 & 88.8\\
% Vis          &  70.4 & 56.3 &  83.4 & 76.7\\
% Lang         &  70.1 & 55.1 &  83.5  & 76.9\\
% Head         &  23.1 & 22.0 &  65.9 & 62.0\\
% Vis + Lang       &  72.1 & 59.3 &  83.7 & 78.7\\
% Vis + Head       &  50.3 & 43.3 &  77.8 & 72.0\\
% Lang + Head      &  55.8 & 46.5 &  80.7 & 74.4\\
% \textbf{Full} & \textbf{72.5} & \textbf{60.0} & \textbf{84.0} & \textbf{80.0}\\
% \bottomrule
% \end{tabular}
% \end{small}
% \end{center}
% \end{table}

{Table~\ref{tbl:all_abl} clarifies which components are responsible for the gains. Language anchoring provides the largest improvement because it ties visual features to the fixed semantic grouping used by the router. Separation gives a smaller but consistent gain by reducing redundancy across concept pathways and class directions. The text-encoder and clustering results are close across alternatives, which suggests that CoR does not depend on a single language backbone or a fragile clustering algorithm. We also perform routing ablation (Table \ref{tab:routing-ablation}) where vision and language play a stronger role and head entropy plays a minor role. Routing accuracy for other benchmarks is provided in Appendix.}

%The important design choice is not the exact clustering implementation, but the use of a stable semantic partition to organize online plasticity.

We also evaluate robustness to natural corruptions such as noise, blur, weather, and sensor perturbations \cite{hendrycksbenchmarking}. Figure~\ref{fig:corrupt} shows that CoR improves over full fine-tuning, and CoR++ gives the strongest results under several corruptions. This behavior is consistent with the framework design. CoR consistently outperforms full fine-tuning, and CoR++ produces the strongest results especially in blur, fog, and contrast. {The frozen backbone preserves general features that are less sensitive to noise or blur than fine-tuned representations and concept routing further confines updates to semantically consistent subspaces.}
% the model bases decisions on object structure (shape/parts/relations) making it less sensitive to noise or blur.
Detailed parameter counts and additional sensitivity to the number of concept groups is reported in the appendix.

\section{Conclusion}

We focus on the online Domain-incremental learning setting, where non-stationary data streams require rapid adaptation without replay under tight compute and memory budgets. While pre-trained encoders provide strong, transferable representations, naive fine-tuning under domain shift often overfits to the most recent domain and erodes previously learned structure. Our goal is to enable \emph{targeted plasticity} for all domains while mitigating forgetting. To this end, we propose {Concept Routing}, which leverages language-induced semantic groups and lightweight concept router heads \textbf{CoR} to confine learning to concept-consistent pathways, reducing gradient cross-talk while also maintaining positive forward transfer. We further introduce \textbf{CoR++}, which adds controlled low-rank adaptation in the final encoder blocks without destabilizing the majority of the pretrained representation. Across multiple architectures and Domain-IL benchmarks, CoR and CoR++ consistently outperform strong PTM-based continual learning baselines while updating only a small fraction of parameters, demonstrating that semantic and conceptual organization and routing is an effective technique for stable and efficient continual adaptation under distribution shift.

\section*{Impact Statement}

Our work provides a novel framework for efficient continual adaptation under distribution shift. By organizing updates around semantic concepts and limiting the trainable footprint, the proposed framework supports deployment in resource-constrained settings where storage, privacy, and latency considerations restrict replay or large-scale retraining. At the same time, grounding adaptation in human-meaningful semantic structure and using lightweight updates provides a practical and resource-efficient path to continual learning under real-world distribution shifts, for both academic research and industry practitioners seeking continual adaptation of pre-trained models.

{
    \small
    \bibliographystyle{ieeenat_fullname}
    \bibliography{main}
}
%%%%%%%%%%%%%%%%%%%%%%%%%%%%%%%%%%%%%%%%%%%%%%%%%%%%%%%%%%%%%%%%%%%%%%%%%%%%%%%
%%%%%%%%%%%%%%%%%%%%%%%%%%%%%%%%%%%%%%%%%%%%%%%%%%%%%%%%%%%%%%%%%%%%%%%%%%%%%%%
% APPENDIX
%%%%%%%%%%%%%%%%%%%%%%%%%%%%%%%%%%%%%%%%%%%%%%%%%%%%%%%%%%%%%%%%%%%%%%%%%%%%%%%
%%%%%%%%%%%%%%%%%%%%%%%%%%%%%%%%%%%%%%%%%%%%%%%%%%%%%%%%%%%%%%%%%%%%%%%%%%%%%%%
\newpage
\appendix
\onecolumn

\section{Appendix}

\subsection{Idea and Motivation}

Online domain-incremental learning is a strict and realistic continual-learning regime where data arrive once in a non-stationary stream, replay is constrained or disallowed, and models must update on-the-fly while retaining prior competence. This regime is not well served by many adapter- or prompt-based methods, which often assume multiple epochs, prompt pools, or domain-specialized modules. Such approaches either require repeated passes to stabilize training, or they specialize capacity by domain identity, effectively relearning the same class semantics per domain and amplifying recency bias. In online Domain-IL, the label space is fixed and the shift occurs in the input distribution, so the dominant failure mode is interference across domains for the same classes. As a result, methods that rely on task/domain identifiers or domain-conditioned routing cannot reliably reuse class evidence accumulated elsewhere, and their performance degrades under ID-free streaming shifts.

Our approach instead controls \emph{where} updates are expressed through semantic structure. We first induce a partition of the label space using language embeddings, producing a small set of concept groups. Each group is modeled by a lightweight CoR head, and each incoming sample updates the head associated with its concept group. At inference, the group is unknown, so CoR routes each sample using fused evidence from language prototypes, online visual prototypes, and head confidence. This concentrates gradient signal within semantically aligned pathways, reduces cross-group interference, and enables parameter sharing for related classes across all domains. For severe shifts, CoR++ adds limited low-rank adaptation in the final backbone blocks to recondition high-level features while keeping most pretrained representations stable. Overall, the resulting system supports single-pass adaptation with a small trainable footprint and improves both final and anytime accuracy under strict online budgets.

\subsection{Methodology}

\paragraph{Clustering and choice of \texorpdfstring{$K$}{K}.}
Before the stream begins, each class \(c\in\mathcal{C}\) is associated with text metadata \(t_c\), such as a class name, description, or attribute string. We embed this text with a pretrained language model to obtain
\(e_c=\mathrm{PLM}(t_c)\in\mathbb{R}^{d}\) and \(\ell_2\)-normalize \(z_c = e_c / \lVert e_c\rVert_2\).
We form concept groups by running \(k\)-means on \(\{z_c\}\):
\[
\{\mathcal{S}_1,\dots,\mathcal{S}_K\}
=\arg\min_{\{\mathcal{S}_k\}}
\sum_{k=1}^{K}\sum_{c\in\mathcal{S}_k}
\bigl\lVert z_c-\mu_k\bigr\rVert_2^{2},
\qquad
\mu_k=\frac{1}{|\mathcal{S}_k|}\sum_{c\in\mathcal{S}_k} z_c .
\]
For each group we store a fixed language prototype
\[
L_k=\operatorname{normalize}(\mu_k)\in\mathbb{R}^{d},
\]
used for language anchoring during training and for ID-free routing during inference.

{To choose \(K\), we sweep \(K\in[K_{\min},K_{\max}]\) and select the value maximizing the
silhouette score:
\[
\hat K=\arg\max_{K}\; s(K),\qquad
s(K)=\frac{1}{|\mathcal{C}|}\sum_{c\in\mathcal{C}}
\frac{b(c)-a(c)}{\max\{a(c),\,b(c)\}},
\]
where \(a(c)\) is the mean intra-cluster distance for class \(c\) and \(b(c)\) is the
smallest mean distance from \(c\) to any other cluster.}

In practice we apply a light refinement to keep groups compact and shareable.
Singleton groups are merged with their nearest neighbor, oversized groups may be split
with 2-means, and we enforce \(K_{\min}\le K\le K_{\max}\) to avoid degenerate cases
\(K{=}1\) (one global head that overwrites) and \(K{\approx}|\mathcal{C}|\)
(no cross-class sharing). This yields semantically coherent, domain-agnostic partitions.

\paragraph{Dynamic Routing Scores}
Given an input $x$ from an unknown domain, extract features
$z = f(x) \in \mathbb{R}^D$ and normalize $\hat z = z / \lVert z \rVert_2$.

Project vision features to the language space using the learned map $P \in \mathbb{R}^{d \times D}$ from the main paper:
$\tilde e \;=\; \operatorname{normalize}(Pz) \in \mathbb{R}^{d}$.
Let $V_g \in \mathbb{R}^{D}$ be the visual prototype of group $g$, computed from online feature means, and let $L_g \in \mathbb{R}^{d}$ be the fixed language prototype. The visual and language scores are
\begin{equation}
s_g^{\mathrm{vis}} \;=\; \hat z^\top V_g,
\qquad
s_g^{\mathrm{lang}} \;=\; \tilde e^\top L_g.
\end{equation}

For each group head \(H_g\), the confidence score is the negative entropy of its predicted distribution. Lower entropy indicates a more confident group-specific prediction:
\begin{equation}
s_g^{\mathrm{head}}
=
-\mathcal{H}(p_g)
=
\sum_{c \in \mathcal{S}_g} p_g(c)\log p_g(c),
\qquad
p_g=\mathrm{softmax}(H_g(z)).
\end{equation}

In implementation, each routing branch is standardized using running per-group means and standard deviations, which keeps the visual, language, and head-confidence scores on comparable scales:
\begin{equation}
\bar s_g^{r} \;=\; \frac{s_g^{r} - \mu_g^{r}}{\sigma_g^{r} + \varepsilon},
\qquad
r\in\{\mathrm{vis},\mathrm{lang},\mathrm{head}\}.
\end{equation}
\begin{equation}
S_g \;=\; \alpha_{\mathrm{vis}}\,\bar s_g^{\mathrm{vis}}
\;+\; \alpha_{\mathrm{lang}}\,\bar s_g^{\mathrm{lang}}
\;+\; \alpha_{\mathrm{head}}\,\bar s_g^{\mathrm{head}},
\qquad
\alpha_{\mathrm{vis}}+\alpha_{\mathrm{lang}}+\alpha_{\mathrm{head}} = 1.
\end{equation}
Unless otherwise stated, we use \(\alpha_{\mathrm{vis}}=0.4\), \(\alpha_{\mathrm{lang}}=0.4\), and \(\alpha_{\mathrm{head}}=0.2\). The routed group is \(\hat g = \arg\max_g S_g\), and prediction is made with \(H_{\hat g}\).

\subsection{Results}

\begin{table}[t]
\caption{{Baseline performances on DN4IL ($N{=}6$ domains/tasks).}}
\label{tab-app:ptm}
\begin{center}
\begin{small}
\begin{tabular}{l|l|c|c}
\toprule
 & \multirow{2}{*}{Method} & \multicolumn{2}{c}{DN4IL (N=6)} \\
\cmidrule(lr){3-4}
 &  & Acc & \#P \\
\midrule
\multirow{2}{*}{Trainable Encoder}
  & PTM + 1 CLS      & 14.97 & 11.2M \\
  & PTM + ``N'' CLS  & 7.79  & 11.4M \\
\midrule
\multirow{2}{*}{Frozen Encoder}
  & PTM + 1 CLS      & 6.66 & 51.3k \\
  & PTM + ``N'' CLS  & 12.69 & 300k \\
\midrule
\multirow{2}{*}{\shortstack{Frozen Encoder $+$\\ CoR Groups}}
  & CoR              & 20.45 & 313k \\
  & CoR++         & 29.83 & 4.0M \\
\bottomrule
\end{tabular}
\end{small}
\end{center}
\end{table}

\begin{figure}[!ht] 
\begin{center}
\includegraphics[width=0.45\linewidth]{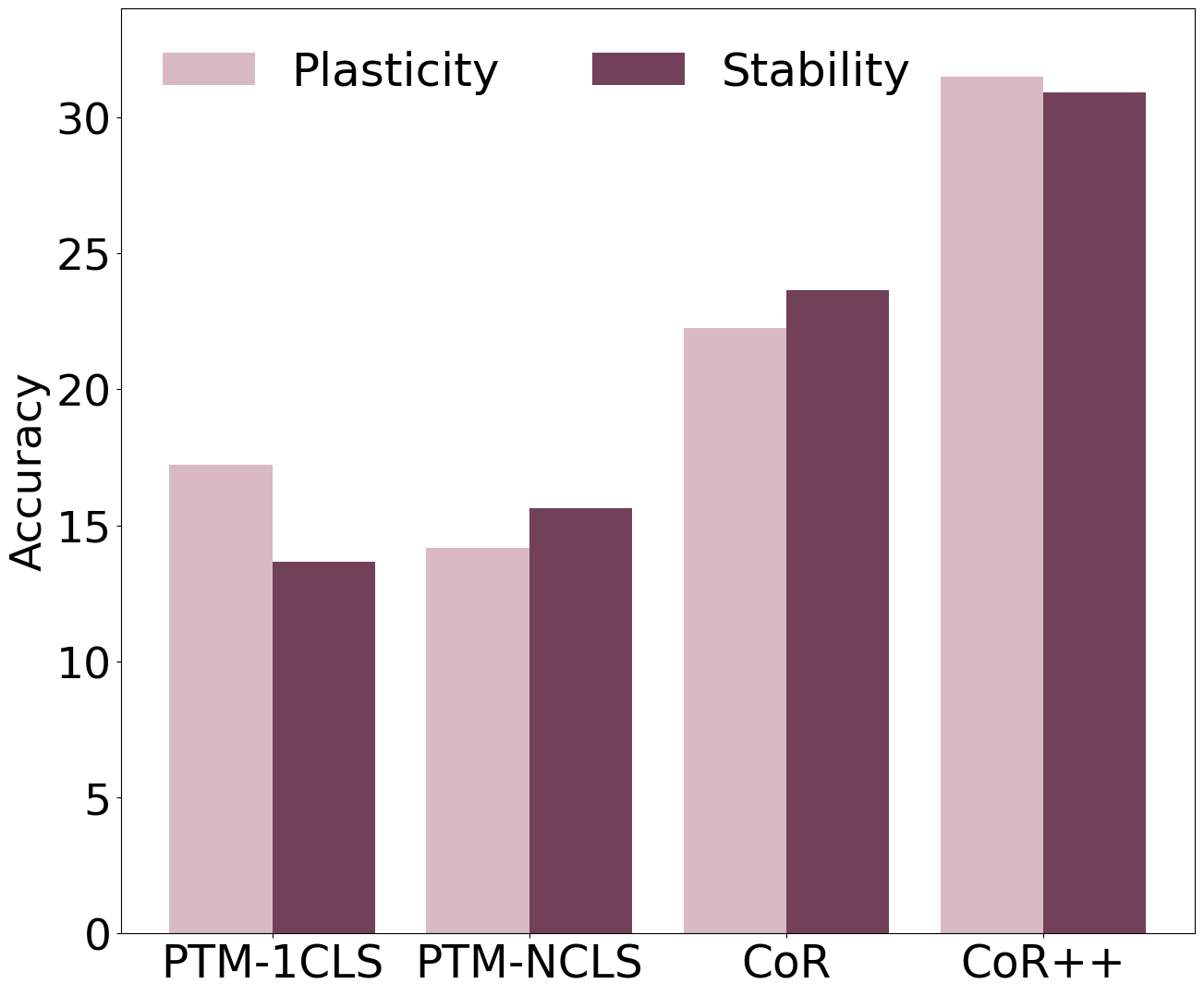}
\caption{{Plasticity-stability analysis of pretrained ResNet-18 models trained with a single shared head, domain-wise heads, and CoR heads. Plasticity shows enhanced adaptation to new tasks while stability is the ability to retain old information.}}
\label{fig:ps-dn4il}
\end{center}
\end{figure}

\subsection{Plasticity Stability Analysis}

{Continual learners must balance plasticity, which reflects rapid adaptation to a new domain, and stability, which reflects retention on earlier domains. Following standard practice, we quantify plasticity as the average accuracy when each domain is first learned, and stability as the average accuracy on all previous domains after the final domain.}

{Let $a_{t,k}$ denote the accuracy on domain $k$ after the model has been trained up through domain $t$, forming a $T{\times}T$ accuracy matrix. Following the evaluation protocol \cite{gowda2024dual}, we define:}

\begin{align}
\text{Plasticity} = \frac{1}{T}\sum_{t=0}^{T-1} a_{t,t}  ;      
\text{Stability}  = \frac{1}{T-1}\sum_{k=0}^{T-2} a_{T-1,k}
\end{align}                                                                                                       
{Plasticity ($\uparrow$ better) is the mean diagonal accuracy and how accurately the model classifies each domain \emph{immediately after} it is first trained, measuring speed of adaptation to new distributions.
Stability ($\uparrow$ better) is the mean off-diagonal accuracy in the final row and how well the model retains all previously learned domains at the \emph{end of the stream}, measuring resistance to forgetting.}

{Table \ref{tab-app:ptm} compares PTM baselines with a single classifier and with $N$ domain-specific classifiers, each run either by fine-tuning the full encoder or by freezing the encoder and training only the heads. CoR uses a parameter budget comparable to domain-specific heads, yet achieves substantially higher accuracy. This indicates that routing by concept groups is more effective for Domain-IL than naively duplicating heads per domain. Figure \ref{fig:ps-dn4il} further illustrates the plasticity-stability trade-off on DN4IL. With a frozen encoder, PTM+1 CLS adapts to recent domains but overwrites earlier ones. PTM+$N$ CLS improves isolation, but reduces transfer because knowledge does not move across domains. In contrast, CoR improves both metrics by organizing updates within semantically consistent groups.}

\subsubsection{{Forgetting}}

{Let $a_{t,k}$ denote accuracy on domain $k$ after training on domain $t$.
$a_{k,k}$ is accuracy immediately after task $k$ is first trained ; $a_{T,k}$ is accuracy at stream end.}

\begin{equation}
{BWT = \frac{1}{T-1}\sum_{k=1}^{T-1}\bigl(a_{T,k} - a_{k,k}\bigr).}
\label{eq:bwt}
\end{equation}
{$BWT < 0$: catastrophic forgetting. $BWT = 0$: no forgetting. $BWT > 0$: positive backward transfer.}

\begin{equation}
{FRG = \frac{1}{T-1}\sum_{k=1}^{T-1} \max\bigl(0,\; a_{k,k} - a_{T,k}\bigr).}
\label{eq:frg}
\end{equation}
{$FRG \geq 0$ always; it measures average peak accuracy drop, clipped at 0 for tasks that do not forget.}

{Table1 in main paper reports FRG and BWT for all methods on DN4IL and Office-Home. PTM baselines show higher FRG than their scratch counterparts because PTM methods start with strong pretrained features and reach $40-52$\% per-task accuracy; fine-tuning on each new domain then overwrites those shared representations, producing large absolute forgetting. Scratch methods begin at only $5-12$\% accuracy, leaving little to forget in absolute terms.
CoR and CoR++ achieves reduces forgetting and positive BWT (on Office-Home)  because the shared class set across domains means each concept head improves monotonically with more data, retroactively benefiting earlier-task routing. This also proves that forgetting alone as a metric cannot be sufficient and needs to be seen with overal accuracy as well.}

\subsection{{Routing Analysis}}

{CoR partitions the label space into $K$ non-overlapping concept groups and each group head outputs logits only over its own class subset, so a misrouted sample's true class is structurally absent from the selected head: Acc$|$Misroute\,$=\!0\%$ holds for all routing modes and all benchmarks by construction. All results use ID-free inference. Table~\ref{tab-app:routing-summary} reports routing and classification accuracy across all architecture-dataset combinations. Routing under domain shift remains an open challenge. CoR addresses it without a separate trainable routing network, keeping the method single-pass and efficient, and we leave learning adaptive routing objectives to future work.}

\begin{table}[h]                        
  \caption{{CoR routing and classification accuracy (ID-free) across all five benchmarks.}}                          
  \label{tab-app:routing-summary}                                                                                   
  \begin{center}
  \begin{small}                                                                                                     
  \setlength{\tabcolsep}{5pt}
  \begin{tabular}{l ccccc}                                                                                          
  \toprule
   & \shortstack{R18\\DN4IL} & \shortstack{R18\\OH} & \shortstack{ViT\\OH} & \shortstack{ViT\\C50} &                
  \shortstack{ViT\\DN} \\
   % & $K{=}22$ & $K{=}20$ & $K{=}20$ & $K{=}10$ & $K{=}65$ \\
  \midrule                                                                                                          
  RouteAcc (\%) & 26.2 & 72.5 & 84.0 & {93.6} & 55.4 \\
  ClsAcc (\%)   & 20.4 & 60.3 & 80.1 & 84.8   & 52.7 \\                                                      
  \bottomrule     
  \end{tabular}                                                                                                     
  \end{small}     
  \end{center}
  \end{table}

\subsection{{Ablation}}
We provide multiple ablations in the main paper. Here we report sensitivity to \(K\), the number of concept groups, in Table \ref{tab-app:abl_k}. Moving from a single global head to a moderate concept-group partition improves performance because related classes can share update parameters without forcing all classes through one classifier. Very fine partitions can still improve final accuracy in this setting, but they reduce sharing across related classes and increase the number of routing paths. We therefore use \(K{=}16\) for the main DN4IL analysis because it gives a compact partition with strong accuracy and interpretable groups.

\subsection{Experimental Details}

\paragraph{Benchmarks and Streams}
We study online Domain-IL on four standard vision benchmarks. 
{DN4IL}~\cite{gowda2024dual} is a curated subset of DomainNet~\cite{peng2019moment} containing six domains (Real, Clipart, Infograph, Painting, Sketch, Quickdraw) under a fixed class set. 
{DomainNet}~\cite{peng2019moment} contains six domains and a larger shared class set.
{Office-Home}~\cite{venkateswara2017deep} has four domains (Art, Clipart, Product, Real-World), and 
{CORe50}~\cite{lomonaco2017core50} is evaluated with eight training sessions and a fixed 50-class label space. 
Each dataset is processed as a single-pass stream: images arrive once per domain, we shuffle within a domain, and move to the next domain without revisiting previous data (unless a baseline explicitly requires replay). DN4IL images are $64{\times}64$. All other images are of $224{\times}224$ and normalized with ImageNet statistics. Results are averaged over three seeds.

\begin{table}[t]
\caption{Sensitivity to the number of concept groups \(K\) on ResNet-18 DN4IL.}
\label{tab-app:abl_k}
\begin{center}
\begin{small}
\begin{tabular}{l|c|ccccc}
\toprule
& \multicolumn{4}{c}{Resnet18-Dn4IL} \\ \toprule
& 1 head (all classes) & \multicolumn{5}{c}{Semantic Groups}  \\
 \midrule
& K=1 & K=4 & K=8 &K=16 &K=24 &K=28\\
 \midrule
Cluster Score & - &0.0805 &0.0863 &0.0935 &0.0890 &0.0905 \\
\midrule
CoR & 6.66 & 12.90 & 16.01 & \textbf{20.45} &20.62 &20.73 \\
CoR++ & 16.17 &20.20 &24.05 & \textbf{29.83} &30.03 &30.17\\
 \bottomrule
\end{tabular}
\end{small}
\end{center}
\end{table}

% \begin{table}[]
% \centering
% \caption{{Ablation with different text encoders and clustering algorithms}}
% \begin{tabular}{l|c|c|c}
% \toprule
% \multicolumn{4}{c}{R18-DN4IL - K=16 groups} \\
% \midrule
% \multicolumn{1}{c}{} & \multicolumn{3}{c}{Encoder Ablation} \\
% \midrule
% \multicolumn{1}{c}{} & CLIP & BERT & SBERT \\
% \midrule
% CoR & 20.45 & 19.20 & 19.87  \\
% CoR++ & 29.83 & 27.50 & 28.38 \\
% \midrule
%  & \multicolumn{2}{c}{Clustering Ablation} \\
%  \midrule
%  & Kmeans & Gaussian \\
%  \midrule
% CoR & 20.45 & 19.98 & \\
% CoR++ & 29.83 & 28.96 &  \\
% \bottomrule
% \end{tabular}
% \end{table}

% \begin{table}[]
% \centering
% \caption{{Ablation with different loss functions}}
% \begin{tabular}{c|cccc}
% \toprule
% \multicolumn{5}{c}{R18-DN4IL} \\
% \toprule
%  & \multicolumn{4}{c}{Loss Ablation} \\
%  \midrule
%  & CE & + Separation & + Lang\_anchor & + Lang\_anchor + Sep \\
%  \midrule
% \multicolumn{1}{l|}{CoR} & 15.31 & 16.21 & 19.81 & 20.45 \\
% \multicolumn{1}{l|}{CoR++} & 20.64 & 22.64 & 27.98 & 29.83\\
% \bottomrule
% \end{tabular}
% \end{table}

\paragraph{Language-Induced Concept Groups}
{We construct concept groups once before online training. The text metadata \(t_c\) for class \(c\) can be short class-level descriptions (generated using GPT), such as "airplane is a vehicle with wings and engines that moves through the air." ; "A dolphin lives in the water and looks like a smooth, grey fish with a long, pointed mouth". These descriptions are created once only on class names at the beginning of first task (as we have access to all classes at the first task in Domain-IL) and contain no domain-specific information.}

Text features are encoded with a pretrained text encoder (CLIP) \(\ell_2\)-normalized, and clustered with \(k\)-means to form \(K\) disjoint concept groups. We use \(K{=}16\) for DN4IL, \(K{=}20\) for Office-Home, \(K{=}29\) for DomainNet, and \(K{=}10\) for CORe50. The language prototype for a group is the normalized mean of its member text embeddings. Group assignments and language prototypes remain fixed for the entire run. No ID is used at inference.

\paragraph{Architectures and Trainable Modules}
We use ImageNet-1K pretrained \textbf{ResNet-18} and \textbf{ViT-B/16} encoders. CoR freezes the encoder and attaches one \emph{CoR head} per concept group, implemented as a linear classifier from the visual feature space ($D{=}512$ for ResNet-18, $D{=}768$ for ViT-B/16) to the classes in that group. In addition, we train a lightweight \emph{vision$\rightarrow$language} projection \(P\in\mathbb{R}^{d\times D}\) to align visual features with the language space. In \textbf{CoR++}, we further activate low-rank adapters in the encoder tail with rank \(r{=}8\), \(\alpha{=}16\), and dropout \(0.0\). For ResNet-18 we instrument \texttt{layer4} convolutions, and for ViT-B/16 we instrument the last transformer block. All remaining encoder weights stay frozen.

\paragraph{Training and Losses}
Unless noted, each stream is trained for \textbf{one epoch} (online). Batch size is $32$. We optimize only the semantic heads, the vision$\rightarrow$language projection, and (when enabled) LoRA parameters. 
For ResNet-18 we use {SGD} (lr $0.1$); for ViT-B/16 we use {AdamW} (lr $0.001$). 
The objective combines: (i) cross-entropy on the routed head; (ii) a language anchoring term that encourages the projected visual feature to score highest on its group language prototype; and (iii) a separation penalty that discourages redundant directions across group means and within group heads. We set $\lambda_{\text{lang}}{=}0.5$ and $\lambda_{\text{sep}}{=}0.1$ and keep them fixed across datasets.

{Routing - Given input $x$ with backbone feature $f(x)$, three signals are computed per concept group $k$:
\textbf{(i) Visual} $s_k^\text{vis}$: cosine similarity between $f(x)$ and the group's visual prototype (online running mean of training features).
\textbf{(ii) Language} $s_k^\text{lang}$: cosine similarity between $f(x)$ and the group's CLIP text prototype (mean of class attribute embeddings in the group).
\textbf{(iii) Head} $s_k^\text{head}$: softmax confidence from the group's linear head, summed over its class subset.
Each signal is z-score normalised across groups ($\hat{s}$), then fused as:
\begin{equation}
s_k = 0.4\,\hat{s}_k^\text{vis} + 0.4\,\hat{s}_k^\text{lang} + 0.2\,\hat{s}_k^\text{head}.
\end{equation}
The group with the highest $s_k$ is selected; the selected head's argmax over its class subset gives the final prediction.
}

% \paragraph{Dynamic Inference and Calibration}
% At inference, we compute scores from two branches and fuse them: (1) \emph{visual} scores via cosine similarity to vision prototypes; (2) \emph{language} scores via the projected feature against text prototypes. 
% %Each branch is z-score normalized and scaled by a temperature before fusion; we use $\tau_{\text{vis}}{=}0.7$ and $\tau_{\text{lang}}{=}0.8$, and fuse with $w_{\text{vis}}{=}0.6$ and $w_{\text{lang}}{=}0.4$.  
% Unless specified in the ablation, the encoder remains frozen and routing is fully dynamic.

\paragraph{Baselines and Their Resources}
We compare with two families. 
\emph{Online CL baselines} include {oEWC}~\cite{ewc} (online Fisher-based regularization) and {SI}~\cite{si} (path-integral importance), both without replay, plus {ER-ACE}~\cite{caccia2021new} which uses rehearsal with asymmetric cross-entropy to reduce bias. 
\emph{PTM-based CL baselines} include {MEMO}~\cite{zhoumodel} (memory-efficient rehearsal), {L2P}~\cite{wang2022learning} (prompt-pool retrieval for ViT), {DualPrompt}~\cite{wang2022dualprompt} (general+task prompts with routing), and \textbf{SimpleCIL}~\cite{zhou2025revisiting} (streamlined PTM fine-tuning with rehearsal). 
For methods with buffers or prompt pools, we follow the settings in their papers; when they train for multiple epochs (10 to 20), we report their regime while our default remains single-epoch online.

\paragraph{Metrics and Reporting}
We report \textbf{Acc} (final average over all tasks after the last domain) and {AAA} (Averaged Anytime Accuracy, i.e., the mean of per-time average accuracies across the stream). We repeat each experiment with three random seeds and report mean $\pm$ std. Implementation is in PyTorch. Parameter counts in the main paper and the appendix table break down trainables into classifiers, projection head, and LoRA components for full transparency.

\begin{table}[]
\caption{{\textbf{Trainable parameter counts} for each architecture--dataset pair under our two variants.
CoR trains only the concept-group \emph{heads} and the vision$\!\to\!$language \emph{projection} head. CoR++ additionally trains the LoRA components inserted in the backbone tail. Counts are reported as absolute numbers.}}
\label{tbl:params}
\begin{center}
\begin{small}
\begin{tabular}{l l c | l r r r r}
\toprule
Dataset & Arch & \#P & Variant & \multicolumn{1}{c}{Total trainable} & \multicolumn{1}{c}{Classifiers} & \multicolumn{1}{c}{Proj} & \multicolumn{1}{c}{LoRA} \\
\midrule
DN4IL        & ResNet-18 &\multirow{2}{*}{11.23M} & CoR       & 313{,}956   & 51{,}300   & 262{,}656  & -- \\
DN4IL        & ResNet-18 & & CoR++  & 4,008,548         &  51,300        & 262,656        & 3,694,592 \\
\addlinespace[4pt]
Office-Home  & ResNet-18 &\multirow{2}{*}{11.21M} & CoR       & 296{,}001   & 33{,}345   & 262{,}656  & -- \\
Office-Home  & ResNet-18 & & CoR++  & 3{,}654{,}721 & 33{,}345 & 262{,}656  & 3{,}358{,}720 \\
\addlinespace[4pt]
CORe50       & ResNet-18 &\multirow{2}{*}{11.2M} & CoR       & 288,306         & 25,650        & 262,656        & --- \\
CORe50       & ResNet-18 & &CoR++  & 1,967,666         &  25,650        & 262,656        & 1,679,360 \\
\addlinespace[4pt]
Office-Home  & ViT-B/16  &\multirow{2}{*}{86.65M} & CoR       & 443{,}713   & 49{,}985   & 393{,}728  & -- \\
Office-Home  & ViT-B/16 &  &CoR++  & 1{,}185{,}593 & 49{,}985 & 393{,}728  & 741{,}888 \\
\addlinespace[4pt]
CORe50       & ViT-B/16  &\multirow{2}{*}{86.05M} & CoR       & 432{,}178   & 38{,}450   & 393{,}728  &  -- \\
CORe50       & ViT-B/16  & & CoR++  & 805{,}426         & 38{,}450        & 393{,}728        & 373{,}248 \\
\bottomrule
\end{tabular}
\end{small}
\end{center}
\end{table}

\subsection{Concept Groups}

{We use a frozen pretrained vision encoder (ResNet-18 or ViT-B/16) and attach lightweight group-specific CoR heads. To define which classes share a head, we build language-induced concept groups. Each class description is produces by a GPT model, which is a short description of the image. Ex. "airplane is a vehicle with wings and engines that moves through the air." ; "A dolphin lives in the water and looks like a smooth, grey fish with a long, pointed mouth". These descriptions are created once only on class names at the beginning of first task (as we have access to all classes at the task in Domain-IL) and contain no domain-specific information.}

{\(t_c\) is embedded with a pretrained language model, the embeddings are $\ell_2$-normalized and clustered with $k$-means, and the resulting clusters are treated as fixed concept groups. The group centroid serves as a fixed language prototype used for language anchoring and ID-free routing. This grouping is computed once per dataset and remains fixed throughout training, ensuring a domain-agnostic structure that encourages knowledge sharing across related classes while keeping the backbone frozen for CoR.}

\paragraph{{Random Groupings}}

\begin{table}
\centering
\caption{{Random groups analysis  on ResNet18 on two different datasets.}}
\label{app-tab:random}
\begin{tabular}{llccc}
\toprule
& & Semantic & Random\\
\midrule
\multirow{2}{*}{Office-Home} & Cls\% & \textbf{60.3} & $56.8$\\
& Route\% &\textbf{72.5} & 61.3\\
\multirow{2}{*}{DN4IL}& Cls\% & \textbf{20.4} & $16.06$\\
& Route\% &\textbf{26.2} & 19.86\\
\bottomrule
\end{tabular}
\end{table}

{We replace semantic group assignments with random ones (same $K$, matched group sizes, same training) to verify that semantic structure and not multi-head capacity drives performance.
Table \ref{app-tab:random} report routing anc classification accuracies and show that multi-head capacity alone cannot explain our gains. Semantic grouping also achieves higher RouteAcc in all cases}

% \subsection*{DN4IL}

\begin{table}[t]
\centering
\caption{Semantic groups for DN4IL.}
\label{app-tab:sem_groups}
\begin{tabular}{@{}p{0.97\linewidth}@{}}
\toprule
% {[\#]} & \textbf{Group (items)} \\\
\textsc{Air Vehicles}: airplane, helicopter, flying\_saucer, hot\_air\_balloon \\
\textsc{Vehicles}: aircraft\_carrier, bicycle, bus, motorbike, pickup\_truck, train \\
\textsc{Fruits and veggies}: apple, carrot, onion, pear, strawberry, watermelon, banana, asparagus, broccoli \\
\textsc{Hand Tools}: axe, eraser, hammer, pencil, saw, scissors, screwdriver \\
\textsc{Desserts \& Fast Food}: birthday\_cake, ice\_cream, pizza, sandwich, hamburger \\
\textsc{Animals}: bat, bird, mouse, rabbit, raccoon, squirrel \\
\textsc{Animals (aquatic)}: dolphin, fish, shark, whale \\
\textsc{Mammals}: bear, camel, cow, dog, elephant, horse, kangaroo, lion, panda, tiger, zebra \\
\textsc{Indoor Furniture}: bed, chair, couch, dresser, keyboard, table \\
\textsc{Insects / Arachnids}: bee, butterfly, mosquito, spider \\
\textsc{Clothing}: bowtie, jacket, pants, shorts, sock \\
\textsc{Buildings}: bridge, castle, house, skyscraper, windmill \\
\textsc{Nature / Scenes}: bush, cloud, mountain, mushroom, ocean, river \\
\textsc{Household \& Misc.}: calendar, clock, cup, floor\_lamp, frying\_pan, map, marker, teapot, telephone, television, wine\_bottle, wine\_glass \\
textsc{Musical Instruments}: cello, clarinet, guitar, trombone, violin \\
\textsc{Sea}: crab, lobster, octopus, scorpion, snail \\
\bottomrule
\end{tabular}
\end{table}

\begin{table}[!ht]
\centering
\caption{Semantic groups for Office Home.}
\label{app-tab:sem_groups2}
\begin{tabular}{@{}p{0.97\linewidth}@{}}
\toprule
\textsc{Writing Tools}: Eraser, Pencil, Pen, Marker, Push\_Pin \\
\textsc{Storage}: Shelf, File\_Cabinet \\
\textsc{Electronics / Media}: Alarm\_Clock, Speaker, Radio, Webcam, Fan, Printer, TV, Monitor \\
\textsc{Furniture}: Couch, Table, Bed, Chair \\
\textsc{Footwear}: Sneakers, Flipflops \\
\textsc{Kitchen \& Tools}: Spoon, Knives, Paper\_Clip, Scissors, Fork, Ruler, Pan, Hammer \\
\textsc{Office Supplies}: Calendar, Clipboards, Backpack, Notebook, Postit\_Notes, Folder \\
\textsc{Power Tools}: Screwdriver, Drill \\
\textsc{Signage}: Exit\_Sign \\
\textsc{Computing}: Computer, Keyboard, Laptop \\
\textsc{Transport}: Bike \\
\textsc{Cleaning / Hygiene}: Mop, ToothBrush \\
\textsc{Containers \& Misc.}: Mug, Bottle, Helmet, Soda, Trash\_Can, Bucket \\
\textsc{Eyewear}: Glasses \\
\textsc{Office Electronics}: Calculator, Telephone, Mouse \\
\textsc{Kitchen Fixtures}: Kettle, Sink \\
\textsc{Lighting}: Desk\_Lamp \\
\textsc{Decor / Misc.}: Flowers, Toys, Batteries \\
\textsc{Appliances}: Refrigerator, Oven \\
\textsc{Home Decor}: Lamp\_Shade, Candles, Curtains \\
\bottomrule
\end{tabular}
\end{table}

\end{document}